\documentclass[11pt,letterpaper]{article}

\usepackage[
  left=0.86in,right=0.86in,
  top=1.14in,bottom=1.18in,
  headheight=50pt,headsep=15pt,footskip=34pt
]{geometry}
\usepackage[no-math]{fontspec}
\usepackage{microtype}

\usepackage{cite}
\usepackage[hyphens]{url}
\usepackage{graphicx}
\usepackage{amsmath}
\usepackage{amssymb}
\usepackage{booktabs}
\usepackage{multirow}
\usepackage{tabularx}
\usepackage[table,xcdraw]{xcolor}
\usepackage{float}
\usepackage[section]{placeins}

\usepackage{titlesec}
\usepackage{fancyhdr}
\usepackage{caption}
\usepackage{enumitem}
\usepackage{etoolbox}
\definecolor{SeeQRed}{RGB}{196,18,48}
\definecolor{SeeQCite}{RGB}{255,0,128}
\usepackage{hyperref}
\hypersetup{
  colorlinks=true,
  linkcolor=SeeQRed,
  citecolor=SeeQCite,
  urlcolor=blue,
  pdfauthor={Yuanfeng Hu, Zeyi Liu, Zixuan Chen, Jing Zhou, Keke Huang, Chunhua Yang},
  pdftitle={Stop Going Back and Forth: Closed-Loop Global Spatial Memory for Lifelong Object Navigation},
  bookmarksnumbered=true,
  pdfstartview=FitH
}

\setlist[itemize]{leftmargin=1.5em,itemsep=3pt,parsep=0pt,topsep=4pt}
\titleformat{\section}
  {\normalfont\bfseries\color{SeeQRed}\fontsize{13}{15.6}\selectfont}
  {\thesection.}{0.55em}{}
\titleformat{\subsection}
  {\normalfont\bfseries\color{SeeQRed}\fontsize{11.5}{14}\selectfont}
  {\thesubsection.}{0.55em}{}
\titleformat{\subsubsection}
  {\normalfont\bfseries\normalsize}
  {\thesubsubsection.}{0.55em}{}
\titlespacing*{\section}{0pt}{12pt plus 2pt minus 1pt}{5pt}
\titlespacing*{\subsection}{0pt}{10pt plus 2pt minus 1pt}{4pt}
\titlespacing*{\subsubsection}{0pt}{8pt plus 1pt minus 1pt}{3pt}
\AtBeginDocument{%
  \setlength{\abovedisplayskip}{8pt plus 2pt minus 2pt}%
  \setlength{\belowdisplayskip}{8pt plus 2pt minus 2pt}%
  \setlength{\abovedisplayshortskip}{4pt plus 2pt}%
  \setlength{\belowdisplayshortskip}{5pt plus 2pt minus 2pt}%
}
\AtBeginEnvironment{thebibliography}{\fontsize{10.5}{12.6}\selectfont}
\apptocmd{\thebibliography}{%
  \setlength{\itemsep}{3pt}%
  \setlength{\parsep}{0pt}%
  \setlength{\parskip}{0pt}%
}{}{}

\newcommand{\cmark}{\ensuremath{\checkmark}}
\newcommand{\xmark}{\ensuremath{\times}}

\newcommand{\second}[1]{\underline{#1}}
\newcolumntype{L}{>{\raggedright\arraybackslash}X}

\title{Stop Going Back and Forth: Closed-Loop Global Spatial Memory for Lifelong Object Navigation}
\newcommand{\CSUmark}{\textsuperscript{\normalfont 1}}
\author{Yuanfeng Hu\CSUmark, Zeyi Liu\CSUmark, Zixuan Chen\CSUmark,
  Jing Zhou\CSUmark, Keke Huang\textsuperscript{\normalfont 1\textdagger}\ and Chunhua Yang\CSUmark}
\newcommand{\LoopAffiliation}{\CSUmark\ School of Automation, Central South University, China}
\date{}
\makeatletter
\newlength{\LoopLogoWidth}
\newcommand{\LoopHeader}{%
  \makebox[\headwidth][l]{%
    \raisebox{-17pt}{\includegraphics[width=\LoopLogoWidth]{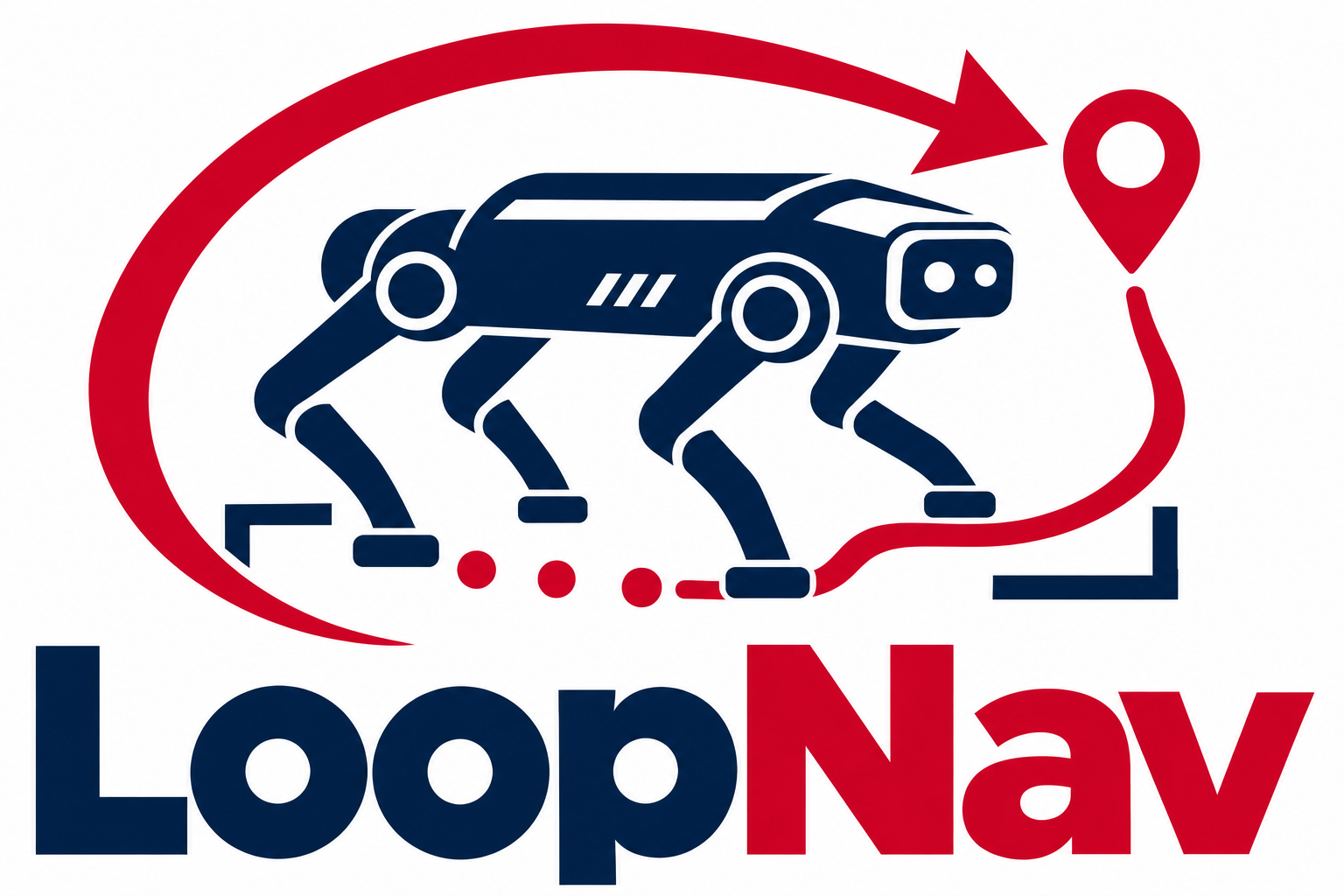}}%
    \hspace{10pt}%
    \parbox[b]{\dimexpr\headwidth-\LoopLogoWidth-10pt\relax}{%
      \centering\normalfont\fontsize{8.2}{10}\selectfont
      \strut\@title\par\vspace{2pt}%
      \hrule height 0.4pt}}}
\fancypagestyle{seeq}{%
  \fancyhf{}%
  \fancyhead[L]{\LoopHeader}%
  \fancyfoot[R]{\fontsize{8.5}{10}\selectfont\thepage}%
}
\fancypagestyle{seeqfirst}{%
  \fancyhf{}%
  \fancyhead[L]{\LoopHeader}%
}
\renewcommand{\maketitle}{%
  \par\begingroup\setlength{\parskip}{0pt}\vspace*{-18pt}%
  \noindent\rule{0pt}{0.8pt}\par
  \vspace{6pt}%
  {\raggedright\color{SeeQRed}\bfseries
    \fontsize{21}{23.5}\selectfont\@title\par}%
  \vspace{8pt}%
  {\raggedright\normalfont\bfseries\fontsize{9.5}{12}\selectfont
    \@author\\%
    {\normalfont\fontsize{8.5}{11}\selectfont\LoopAffiliation}\\%
    {\normalfont\ttfamily\fontsize{8.5}{10}\selectfont
      \{huyuanfeng, huangkeke\}@csu.edu.cn}\par}%
  \vspace{2pt}%
  \noindent\rule{\linewidth}{0.5pt}\par
  \endgroup%
}
\makeatother
\renewenvironment{abstract}
  {\par\noindent\textbf{Abstract: }\ignorespaces}
  {\par\vspace{3pt}}
\begin{document}

\maketitle
\thispagestyle{seeqfirst}
\begingroup
\renewcommand{\thefootnote}{\fnsymbol{footnote}}
\footnotetext[2]{Corresponding author.}
\endgroup
\pagestyle{seeq}

\begingroup
\setlength{\intextsep}{6pt}
\begin{figure}[H]
    \centering
    \includegraphics[width=0.90\textwidth]{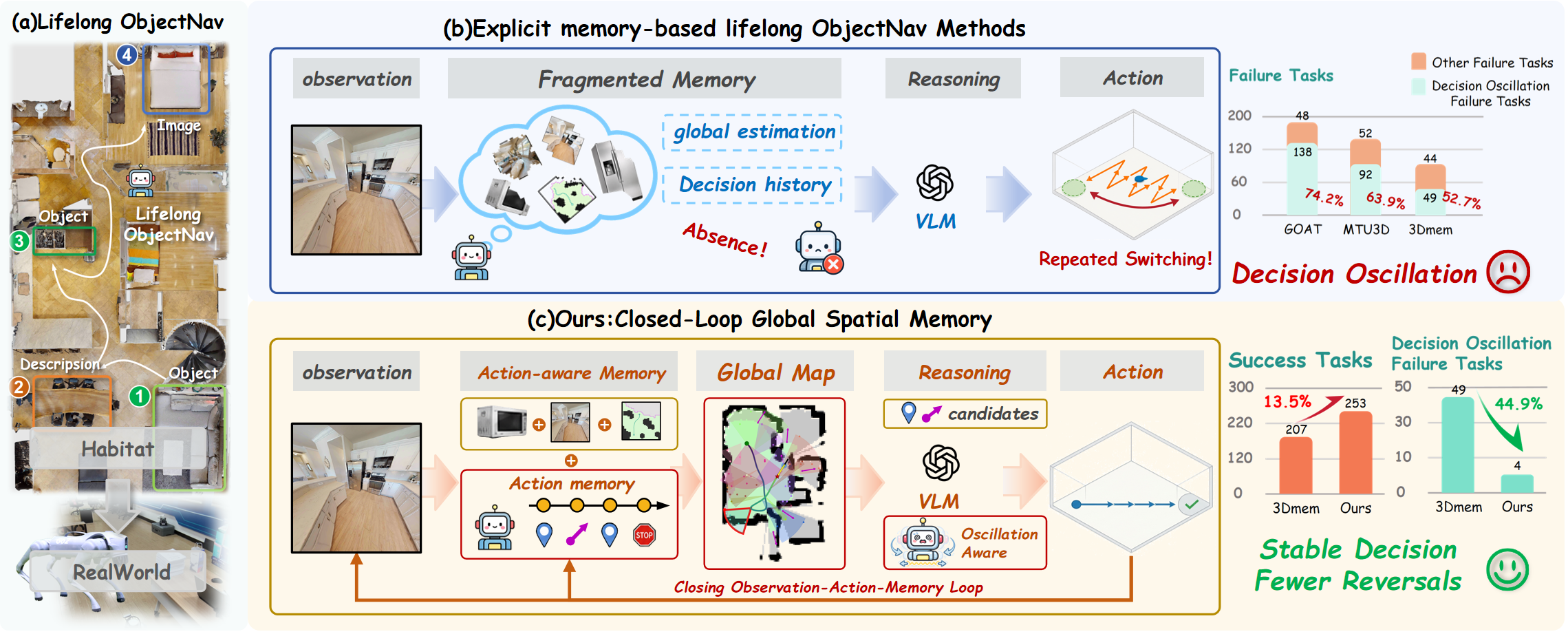}
    \caption{\textbf{(a) Lifelong ObjectNav Setup.} It requires sequential navigation to multimodal goals specified by objects, images, or descriptions in persistent environments. We further demonstrate sim2real transfer by physical-robot deployment. \textbf{(b) Explicit memory-based methods.} They reason over fragmented memories without global spatial reconciliation or decision history, leading to decision oscillation. \textbf{(c) LoopNav Framework(Ours).} LoopNav closes the observation-memory-action loop, enabling more stable decisions and higher success rates in both simulation and the real world.}
    \label{fig:teaser}
\end{figure}

\small
\begin{abstract}
Lifelong object navigation requires embodied agents to solve successive tasks in persistent environments while retaining and reusing knowledge acquired from experience. Existing methods build semantic and geometric memories from egocentric observations, then use VLMs to retrieve targets or select unexplored frontiers. Yet these local memories are fragmented and updated without global reconciliation or feedback from prior actions. Consequently, perceptual errors and short-sighted decisions can repeatedly redirect agents to visited regions, causing \textbf{\underline{Decision Oscillation}}.
We propose \textbf{LoopNav}, a closed-loop global spatial memory framework that integrates global spatial context, recent decisions, and environmental evidence within a unified reasoning state. LoopNav filters noisy observations using semantic, visual, and spatial consistency, integrates trusted memories and frontiers into a global top-down map, and uses recent action history to stabilize VLM planning. Across OGN, OVON, and GOAT-Bench benchmarks, LoopNav achieved the highest success rate, outperforming the strongest baselines by up to 13.5 percentage points while reducing the decision-oscillation failure rate to 7.8\%. It further completes 63 of 75 real-world trials, demonstrating its potential for lifelong navigation in physical indoor environments. \textit{Code} and \textit{videos} are available at \href{https://starhu215.github.io/LoopNav_page/}{\textit{Project Page}}.
\end{abstract}

{\small\textbf{Keywords:} Vision-Based Navigation, Semantic Scene Understanding, Integrated Planning and Learning\par}

\endgroup
\section{Introduction}
Object Navigation (ObjectNav) enables embodied agents to locate target objects in unseen environments by combining visual perception, semantic reasoning, and spatial planning \cite{savva2019habitat, chaplot2020object}. Recent advances in open-vocabulary perception and vision-language models (VLMs) have improved navigation to unseen categories by grounding target semantics and prioritizing promising regions \cite{yin2024sgnav, yuan2024gamap}. However, they mainly address single-goal episodes, an episodic abstraction that omits the continuity of real-world navigation \cite{yokoyama2024vlfm}. As shown in Fig.~\ref{fig:teaser}(a), \textbf{Lifelong ObjectNav} instead requires agents to solve successive multimodal goals in a persistent environment while retaining and reusing knowledge acquired from previous tasks \cite{khanna2024goat, wang2026explore}, making long-term memory essential.

Existing lifelong ObjectNav methods can be mainly divided into either implicit or explicit memory \cite{khanna2024goat}. End-to-end approaches encode observation histories in latent states, but offer limited structured spatial recall \cite{ramrakhya2022habitat, ramrakhya2023pirlnav}. Modular approaches explicitly organize past experience around objects, images, or learned 3D queries, and use these memories to retrieve observed targets or select unexplored frontiers \cite{yuan2024gamap, zhu2025move, yang20253d}. Although explicit memory improves experience reuse, it is largely accumulated from egocentric observations and remains fragmented without global spatial reconciliation.

This fragmentation prevents evidence gathered across time and locations from being consolidated into a stable global estimation \cite{wang2023gridmm, li2024memonav}. Thus, small changes in local evidence can overturn the previous decision, repeatedly redirecting the agent between remembered target candidates and unexplored frontiers, or back to regions it has just examined. We refer to this recurrent reversal as \textbf{\underline{Decision Oscillation}}, as shown in Fig.~\ref{fig:teaser}(b). It is a major failure mode in lifelong navigation: repeated decision reversals consume the limited budget and inject redundant observations into an already fragmented memory, creating a self-reinforcing failure cycle. Systematic failure analysis shows that, under the evaluated settings, decision oscillation accounts for up to 74.2\% of all failed episodes. We claim that breaking this cycle requires not merely preserving experience but maintaining decision consistency over time, continually integrating accumulated evidence with exploration progress.

To this end, we propose \textbf{LoopNav}, a closed-loop global spatial memory framework for lifelong ObjectNav. Different from methods that reason over fragmented memories, LoopNav maintains a globally reconciled spatial state and continually updates it with new observations and history decisions, as shown in Fig.~\ref{fig:teaser}(c). Specifically, LoopNav first filters unreliable observations by semantic, visual, and spatial consistency checks. It then organizes object memories, scene snapshots, and unexplored frontiers into a unified top-down map, enabling the VLM to compare candidates within a shared global context. Finally, it feeds recent high-level decisions back into selection to suppress repeated switching and revisiting. Across three ObjectNav benchmarks, OGN, OVON, and GOAT-Bench, LoopNav achieves state-of-the-art performance, improving the success rate (SR) by up to 13.5 percentage points while reducing oscillation-induced failures to 7.8\%. Moreover, LoopNav succeeds in 63 of 75 real-robot trials spanning diverse goal types, achieving an 84\% SR. Our contributions are summarized as follows:
\begin{itemize}
    \item We propose LoopNav, a closed-loop global spatial memory framework that maintains coherent spatial knowledge and decision history to mitigate decision oscillation in lifelong ObjectNav.
    \item We develop consistency-gated memory consolidation to filter unreliable observations, global top-down synthesis to unify objects, snapshots, and frontiers, and oscillation-aware feedback to stabilize VLM-based subgoal selection against repeated reversals.
    \item We validate LoopNav under three large-scale benchmarks and a set of real-world navigation tasks, demonstrating consistent improvement across diverse settings in task success and decision stability.
\end{itemize}

\section{Related Work}
\subsection{Lifelong Embodied ObjectNav}
It requires agents to complete sequential goal navigation tasks in unknown environments while accumulating and reusing experience across tasks. \textbf{(1) Object-centric approaches} organize semantic entities and relations by open-vocabulary object representations \cite{zhao2024over, chang2023goat}, whereas \textbf{(2) image-centric approaches} compress past observations into queries for episodic or visual memory \cite{zhu2025move, ren2025astranav, yang20253d}. Although both improve cross-task knowledge reuse, they primarily record environmental content. Memory therefore supports decision-making mainly by one-way retrieval, offering little control over repeated visits or subgoal reversals. LoopNav instead combines a globally reconciled spatial state with recent decision history, allowing environmental evidence and prior behavior to jointly guide subgoal selection.

\subsection{Spatial Memory} 
It determines how navigation experience is represented, updated, and retrieved. \textbf{(1) Implicit methods} encode observations and actions in latent representations, facilitating end-to-end learning but making spatial relations difficult to reuse across tasks \cite{ramrakhya2022habitat, chen2021history}. \textbf{(2) Explicit methods} maintain object nodes, scene snapshots and topological graphs as external memory, supporting incremental updates and retrieval \cite{an2022bevbert, wang2023gridmm, gu2024conceptgraphs, chen2024mapgpt, yin2024sgnav}. Yet many store these sources separately and VLMs evaluate candidates from fragmented local contexts. LoopNav instead reconciles objects, scene snapshots, and exploration frontiers into a unified global top-down state, enabling direct comparison within a shared spatial context.

\subsection{Decision Consistency and Oscillation}
Decision consistency has been explored in other areas. Non-myopic methods jointly optimize ordered viewpoint sequences to reduce backtracking \cite{vutetakis2025active}, while autonomous-driving methods retain prior decisions by history-aware costs or policy-based planning \cite{li2023integrated}. These methods reduce noise-driven reversals but mainly target trajectory- or policy-level continuity \cite{kobayashi2022l2c2}. By contrast, high-level oscillation between memory-based targets and unexplored regions under fragmented spatial evidence remains insufficiently studied in lifelong ObjectNav. LoopNav maintains an action memory and feeds recent revisits and switches back into candidate evaluation, suppressing reversals.

\section{Method}
% LoopNav FrameWork/Method：
% Problem & Overview
% (Memory)感知+记忆:Consistency-Gated Memory Consolidation
% (top-down map)认知:Global Top-down Synthesis
% (Decision)决策:oscillation-aware Close-loop Decision
% We propose an action-aware spatial memory framework for lifelong ObjectNav. It consolidates observed objects, scene snapshots, unexplored frontiers, and historical decisions into a memory through semantic, visual, and spatial consistency verification. The trusted memory is registered onto a geometric map to form a global top-down representation, over which a VLM jointly reasons about remembered regions and unexplored space. Recent action history further constrains decision oscillation, while a geometric planner converts the selected candidate into an executable waypoint. New observations then update the memory and subsequent decisions in a closed loop. 

\begin{figure}[H]
    \centering
    \includegraphics[width=1\textwidth]{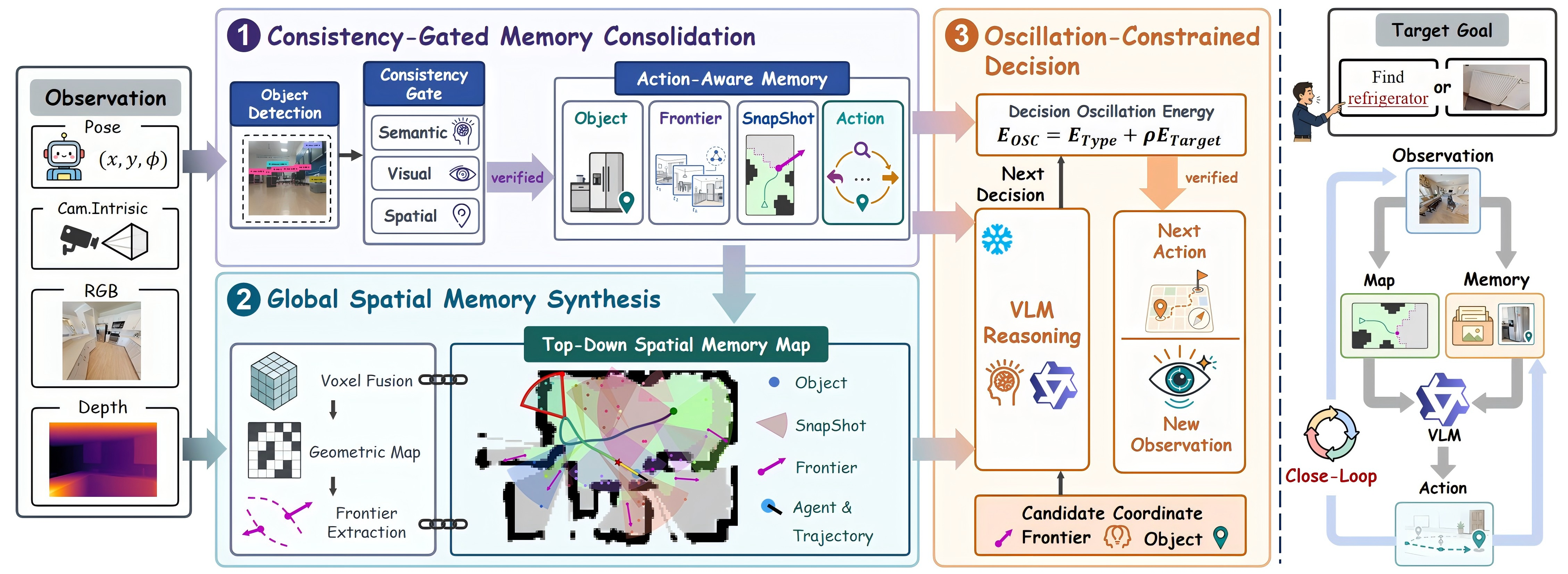}
    \caption{\textbf{Framework of LoopNav.} We form a closed-loop lifelong navigation system by consolidating action-aware spatial memory through semantic, visual, and spatial consistency checks, synthesizing a global top-down memory map, and constraining VLM-based subgoal selection with recent action history to suppress decision oscillation.}
    \label{fig:Framework}
    
\end{figure}

In this section, we first formulate lifelong ObjectNav as sequential navigation with persistent memory (Part~1). Then we construct an action-aware spatial memory and consolidate observations through semantic, visual, and spatial consistency gating (Part~2). Next, we synthesize trusted object, snapshot, and frontier memories into a global top-down representation for VLM reasoning (Part~3). Finally, we combine memory-space candidate reasoning, oscillation-aware constraints, and geometric grounding to select executable waypoints and close the observation-memory-action loop (Part~4).
Our overall pipeline is shown in Fig.~\ref{fig:Framework}.

\subsection{Problem Statement}

Lifelong ObjectNav requires an agent to solve a sequence of navigation tasks in the same environment while preserving and updating knowledge acquired from previous tasks. Since the environment state is not directly observable, the agent must infer the scene from local observations and reuse accumulated knowledge for subsequent navigation.

At time step $t$, the agent receives a set of RGB-D observations from $V_t$ viewpoints:
\begin{equation}
o_t=
\left\{
I_t^v,D_t^v,P_t^v
\right\}_{v=1}^{V_t}
\end{equation}
where $I_t^v\in\mathbb{R}^{H\times W\times 3}$ and
$D_t^v\in\mathbb{R}^{H\times W}$ denote the RGB image and aligned depth map of the $v$-th viewpoint, respectively. The camera pose is represented as
$P_t^v=(X_t^v,Y_t^v,\phi_t^v)\in\mathbb{R}^{3}$, where $X_t^v$ and $Y_t^v$ specify its position in the world coordinate system and $\phi_t^v$ denotes its yaw angle. Based on these observations and previously accumulated knowledge, the agent infers scene information and generates navigation decisions until the current target is found.

\subsection{Consistency-Gated Memory Consolidation}
\subsubsection{Action-Aware Spatial Memory}
To support persistent reasoning across sequential navigation tasks, we maintain a unified action-aware spatial memory composed of object, snapshot, frontier, and action memories:
\begin{equation}
\mathcal{M}_t=
\mathcal{M}_t^{\mathrm{obj}}
\cup
\mathcal{M}_t^{\mathrm{snap}}
\cup
\mathcal{M}_t^{\mathrm{front}}
\cup
\mathcal{M}_t^{\mathrm{act}}
\end{equation}

For each RGB-D observation, detected objects are projected from the camera frame into the world coordinate system using the estimated camera pose. Each object entry stores its semantic category, three-dimensional position, visual representation, and observation history.

Spatially adjacent and co-visible objects are further grouped into scene-level snapshots. The \textit{k}-th snapshot is represented as:
\begin{equation}
s_k=
\left(
I_k,
\mathbf{p}_k^{\mathrm{obs}},
\mathcal{O}_k,
\{(i,q_i)\}_{i\in\mathcal{O}_k}
\right)
\end{equation}
where $I_k$ denotes the representative observation image, $\mathbf{p}_k^{\mathrm{obs}}$ is the camera position from which the snapshot is captured, and $\mathcal{O}_k$ contains the identifiers of the objects associated with the snapshot. For each object $i\in\mathcal{O}_k$, $q_i$ records the object-specific observation quality of $i$ within the snapshot. This representation preserves both the scene-level visual context and the reliability of the constituent object observations.

In addition, we explicitly maintain a sliding action memory that records each high-level action type, target, spatial entity, and reasoning context. This representation captures not only what and where the agent has observed, but also which regions have been selected, revisited, or explored.
\subsubsection{Consistency-Gated Memory Update}
To prevent noisy observations from corrupting long-term memory, each observation $o_t$ is first associated with a candidate memory entry $m$ according to geometric proximity and visual similarity. We define its goal-conditioned consistency likelihood as
\begin{equation}
C(o_t,m,g_t) =
w_s S_{\mathrm{sem}}(o_t,m,g_t)
+ w_v S_{\mathrm{vis}}(o_t,m)
+ w_p S_{\mathrm{spa}}(o_t,m)
\end{equation}
where $g_t$ is the current navigation goal. The normalized consistency terms $S_{\mathrm{sem}}$, $S_{\mathrm{vis}}$, and $S_{\mathrm{spa}}$ are computed from semantic, visual, and geometric similarities, respectively, and $w_s+w_v+w_p=1$. The memory is then updated through consistency gating:
\[
\mathcal{M}_{t+1}=\begin{cases}
U(\mathcal{M}_t,o_t), &
\text{if } C(o_t,m,g_t) \geq \tau,\\
\mathcal{M}_t, &
\text{otherwise}.
\end{cases}
\]
where $U(\cdot)$ updates the associated memory entry using the accepted observation. If no existing entry is associated with $o_t$, a new entry is initialized. Consistent observations are consolidated into long-term memory, while conflicting or unreliable evidence is rejected, preventing transient perception noise from contaminating subsequent spatial reasoning.

\subsection{Global Spatial Memory Synthesis}
\subsubsection{Geometric Map and Frontier Construction}
To provide a globally consistent spatial foundation, we integrate sequential RGB-D observations into a volumetric map. The continuous world space is discretized into voxels as $\left\lfloor
\frac{\mathbf{x}_w-\mathbf{o}}{\Delta}
\right\rfloor,$ where $\mathbf{x}_w$ is a point in the world coordinate system, $\mathbf{o}$ denotes the map origin, and $\Delta$ is the voxel resolution. Each voxel maintains its fused geometric value, accumulated observation weight, and exploration state. Depth evidence is integrated over time through weighted fusion: $W_{t-1}(\mathbf{v})+w_t.$The volumetric representation is then projected onto the navigation plane to obtain a two-dimensional geometric map:
\begin{equation}
M_t^{geo}(x,y)\in\{unknown,free,explored\_free,obstacle\}
\end{equation}

Based on the connected free-space region $\mathcal{R}_t$ reachable from the current agent position, frontier cells are defined as unknown cells adjacent to reachable free space:
$\mathcal{D}_t
=
\left\{
\mathbf{x}\in\mathcal{U}_t
\;\middle|\;
\mathcal{N}(\mathbf{x})\cap\mathcal{R}_t\neq\emptyset
\right\},$
where $\mathcal{U}_t$ denotes the unknown region and $\mathcal{N}(\mathbf{x})$ is the local neighborhood of cell $\mathbf{x}$. The resulting cells are clustered according to spatial connectivity, while those without a feasible path are removed. Each retained cluster $\mathcal{C}_i$ is represented as
\begin{equation}
F_i=
\left(
\mathbf{c}_i,\mathbf{d}_i,I_i,\mathbf{p}_i
\right),
\quad
\mathbf{p}_i
=
\arg\min_{\mathbf{p}\in\mathcal{R}_t}
\left\|
\mathbf{p}-\mathbf{c}_i
\right\|_2
\end{equation}
where $\mathbf{c}_i$, $\mathbf{d}_i$, $I_i$, and $\mathbf{p}_i$ denote the cluster center, exploration direction, local observation, and reachable boundary point, respectively. These candidates update the Frontier Memory and represent the available transitions from explored space to unexplored regions.

\subsubsection{Top-Down Spatial Memory Map}
The semantics of the top-down representation are derived from registering memory entries onto the geometric map. Each object is rendered with its category name and an arrow pointing to its location, preserving semantic identity and global position.
A snapshot is represented as a scene-level field of view anchored at its observation position. For a snapshot $s$, let $(r_s,c_s)$ denote its observation location on the map and $(r_i,c_i)$ the projected position of an object $i\in\mathcal O_s$. The relative direction from the snapshot to each object is computed as
\begin{equation}
\theta_i=\operatorname{atan2}(r_i-r_s,c_i-c_s)
\end{equation}
The angular range of the snapshot is determined by:
\begin{equation}
\theta_{min}=\min_i\theta_i-\delta_\theta,\quad
\theta_{max}=\max_i\theta_i+\delta_\theta
\end{equation}
where $\delta_\theta$ provides a small angular margin. 

The snapshot is therefore rendered as a sector originating from its observation position and covering the relative directions of its associated objects. This representation preserves the historical viewpoint and scene-level spatial context.

Each frontier is rendered at its global position with a directional arrow pointing toward the adjacent unknown region. The agent is represented by its current position and heading, while the previously selected snapshot or frontier is highlighted to expose the ongoing navigation decision. The final top-down spatial map is written as
\begin{equation}
M_t^{\mathrm{top}}
=
\operatorname{Render}
\left(
M_t^{\mathrm{geo}},
\mathcal{M}_t^{\mathrm{obj}},
\mathcal{M}_t^{\mathrm{front}},
\mathbf{p}_t,
\psi_t,
a_{t-1}
\right)
\end{equation}
where $\mathbf{p}_t$ and $\psi_t$ denote the agent position and orientation, and $a_{t-1}$ denotes the previously selected high-level target. The representation jointly encodes geometric accessibility, persistent object semantics, scene-level observation structure, unexplored directions, and the current behavioral state, providing explicit global spatial memory for subsequent VLM reasoning.

\subsection{Oscillation-Constrained Closed-Loop Decision}
\subsubsection{Memory-Space Candidate Reasoning}
At each decision step, the agent selects the next high-level navigation target by reasoning over previously observed regions and unexplored space. The action-aware belief state is represented as
\begin{equation}
\mathcal{B}_{t}
=
(
\mathcal{M}_{t}^{obj},
\mathcal{M}_{t}^{snap},
\mathcal{F}_{t},
M_t^{\mathrm{top}},
\mathcal{A}_{t-K:t-1}
)
\end{equation}
where $\mathcal{F}_t=\mathcal{M}_t^{\mathrm{front}}$ is the frontier set and $\mathcal{A}_{t-K:t-1}$ contains the last $K$ high-level decisions. History is supplied to the VLM as chronological text recording task ID, action type, target ID, location, and execution status. The candidate space contains both memory-based and exploration-based targets:
$\mathcal{C}_{t}
=
\mathcal{C}_{t}^{snap}
\cup
\mathcal{C}_{t}^{front}$
Memory candidates are snapshot--object pairs for approaching observed objects; frontier candidates are reachable regions for exploration. The candidate count has no fixed cap. Given the goal, candidate observations, egocentric view, and synthesized top-down map, the VLM performs memory-grounded target reasoning. It selects a memory candidate when reliable target evidence exists; otherwise, it chooses the frontier most likely to reveal the target or reduce environmental uncertainty.
% A snapshot candidate represents a previously observed region and its associated objects, whereas a frontier candidate represents a reachable transition toward unexplored space. The VLM receives the goal instruction, candidate observations, current egocentric view, and synthesized top-down spatial map. It first performs memory-grounded target reasoning to determine whether an existing object or snapshot provides sufficient evidence for the current goal. If reliable target evidence is available, the corresponding memory candidate is selected. Otherwise, the VLM evaluates frontier candidates according to their potential to reveal the target or reduce environmental uncertainty.

\subsubsection{Oscillation Energy and Decision}
We estimate decision oscillation energy from the recent action window:
\begin{equation}
\mathcal{A}_{t-K:t-1}
=
\{a_{t-K},...,a_{t-1}\}
\end{equation}
The action-type switching energy measures frequent transitions between memory-based and frontier-based decisions:
\begin{equation}
E_{\mathrm{type}}(t)
=
\sum_{i=t-K+1}^{t-1}
\mathbf{1}
[
\mathrm{type}(a_i)
\neq
\mathrm{type}(a_{i-1})
]
\end{equation}
Repeated alternation among candidate target identities is measured by
\begin{equation}
\begin{aligned}
E_{\mathrm{target}}(t)
&=\sum_{i=t-K+2}^{t-1}\mathbf{1}\bigl[
id(a_i)=id(a_{i-2})\\
&\qquad\land id(a_i)\neq id(a_{i-1})\bigr]
\end{aligned}
\end{equation}
The overall oscillation energy is defined as:
\begin{equation}
E_{\mathrm{osc}}(t)
=
E_{\mathrm{type}}(t)
+
\rho E_{\mathrm{target}}(t)
\end{equation}
where $\rho\geq0$ weights target recurrence.
When $E_{\mathrm{osc}}(t)$ exceeds a threshold $\epsilon$, an action-history constraint is activated during candidate selection:
\begin{equation}
\label{eq:osc-decision}
a_t
=
\arg\max_{a\in\mathcal{C}_t}
\left[
Q(a;\mathcal{B}_t,g_t)
-
\lambda_{\mathrm{osc}}
\mathbf{\Phi}
(
a,\mathcal{A}_{t-K:t-1}
)
\right]
\end{equation}

where $Q(\cdot)\in[0,1]$ is the goal-conditioned utility that the VLM assigns to each candidate, $\lambda_{\mathrm{osc}}\ge 0$ is the penalty weight, and $\Phi(a,\mathcal{A}_{t-K:t-1})$ is the increase in $E_{\mathrm{osc}}$ if $a$ were appended to the window. Unlike a fixed hysteresis penalty on the last switch, $\Phi$ accounts for multi-step recurrence and candidate identity, while strong goal evidence can still override it.

\subsubsection{Geometric Execution and Closed-Loop Update}
The selected high-level candidate is converted into an executable navigation point by a geometric grounding module:
\begin{equation}
\mathbf{p}_t^{*}
=
\Gamma
\left(
a_t,
M_t^{\mathrm{top}}
\right)  
\end{equation}
For a memory candidate, the waypoint is grounded using the target location and the observation pose of its associated snapshot, directing the agent to a previously valid and reachable viewpoint. For a frontier candidate, the waypoint is selected near the frontier center toward the corresponding unknown region. A geometric planner then computes a collision-free trajectory, decoupling semantic subgoal selection from motion feasibility.

After execution, the new observation $o_{t+1}$ updates object and snapshot evidence, frontier states, and Action Memory. The closed-loop process is expressed as:
\begin{equation}
o_{t+1}=
\mathcal{H}
\left(
o_t,
\mathcal{M}_t,
M_t^{\mathrm{top}},
\mathcal{B}_t,
a_t,
g_t
\right)
\end{equation}
where $\mathcal{H}$ jointly denotes the action-conditioned observation transition, consistency-gated memory update, global spatial memory synthesis, and subsequent decision generation. This recursive update couples spatial knowledge with action history, enabling subsequent decisions to incorporate new evidence, and recent decision consistency. A subtask ends when the VLM confirms the target in the current view and the agent reaches the grounded viewpoint, or when the step budget is exhausted.

\section{Experimental Results}
Our experiments are designed to answer the following questions: \textbf{Q1.} How does LoopNav perform across goal types and task sequences? \textbf{Q2.} Which components help the agent select and reach a target without decision-oscillation? \textbf{Q3.} How does LoopNav improve task execution behavior and mitigate the underlying causes of navigation failures compared with baselines?  \textbf{Q4.} Which goals remain difficult on a real-world setting?

\subsection{Experimental Setup}\label{Sec4.1}
\subsubsection{Tasks and navigation metrics}
We evaluate LoopNav in HM3D and MP3D~\cite{ramakrishnan2021habitat, chang2017matterport3d}. Object-Goal Navigation (OGN) specifies a target category. Open-Vocabulary Object Navigation (OVON) broadens the target vocabulary. In GOAT-Bench lifelong navigation, the agent pursues successive multimodal goals in the same environment, so evidence collected for one goal can inform later decisions.

A trial succeeds when the agent stops within $1.0\,\mathrm{m}$ of the target. Success rate (SR) measures goal completion. Success weighted by path length (SPL) scales successful trials by the ratio of shortest-path length to traveled distance, capped at one. Failed trials score zero. Final distance to goal (DtG) measures how far the agent stops from the target.

\subsubsection{Decision and trajectory diagnostics}
Decision oscillation rate (DOR) is the fraction of complete $K$-decision windows with $E_{\mathrm{osc}}>\epsilon$. Revisit rate (RVR) is the fraction of grid-cell entries into previously visited cells, excluding stationary steps. These measures capture different behaviors. An agent can alternate between candidates before moving, or retrace a corridor while pursuing a single goal.

For failure attribution, we screen trajectories for threshold crossings and manually review flagged failures to determine whether oscillation contributed to the outcome. 
% In Table~\ref{tab:main-results}, Osc.\ Fail.\ uses failed episodes as its denominator. Fig.~\ref{fig:Failure_tasks_analysis} uses all evaluation episodes so that each failure mode contributes directly to the overall failure rate.

\subsubsection{Baselines}
We compare LoopNav with 11 state-of-the-art baselines. Oscillation statistics for all baselines are computed from the trajectories of our reproduced runs.
We use Qwen3-8B for candidate reasoning and Sam-3 for open-vocabulary detection. Each subtask is limited to 50 steps. VLM-based baselines use the same VLM. Simulation runs on 4 NVIDIA-5090, and one high-level decision takes 4.29\,s on average.

\subsection{Simulation Experiments}

\subsubsection{Quantitative Results}
To assess how performance varies with goal specification and task sequence (Q1), we compare SR and SPL across three benchmarks (Table~\ref{tab:main-results}). LoopNav achieves the highest SR on all three. On OGN, its SR of $75.3\%$ exceeds MSGNav by 1.2 percentage points. The margin over AstraNav-Memory, the strongest SR baseline on OVON and GOAT-Bench, reaches 9.6 points on OVON ($72.1\%$ vs.\ $62.5\%$) and 13.5 points on GOAT-Bench ($83.0\%$ vs.\ $69.5\%$). LoopNav leads in SPL by 8.3 points on OGN and 8.9 points on OVON. On GOAT-Bench, it ranks second in SPL ($45.7\%$ vs.\ $48.9\%$ for 3D-Mem), so its clearest advantage on sequential goals is completion.

\begin{table}[!htbp]
  \centering
  \caption{Comparison with state-of-the-art methods on OGN, OVON, and GOAT-Bench.}
  \label{tab:main-results}
  \footnotesize
  \setlength{\tabcolsep}{1.8pt}
  \renewcommand{\arraystretch}{1.10}
    \begin{tabular*}{\textwidth}{
        @{\extracolsep{\fill}}
        l c ccc c cc cc cc
        @{}
    }
    \toprule
    \multirow{2}{*}[-2pt]{\textbf{Method}} &
    \multirow{2}{*}[-2pt]{\textbf{Venue}} &
    \multicolumn{3}{c}{\textbf{Reasoning Context}} &
    \multirow{2}{*}[-2pt]{\shortstack{\textbf{Osc.}\\\textbf{Fail.} $\downarrow$}} &
    \multicolumn{2}{c}{\textbf{OGN}} &
    \multicolumn{2}{c}{\textbf{OVON}} &
    \multicolumn{2}{c}{\textbf{GOAT-Bench}} \\
    \cmidrule(lr){3-5}
    \cmidrule(lr){7-8}
    \cmidrule(lr){9-10}
    \cmidrule(l){11-12}
    & & \textbf{RGB-D} & \textbf{Memory} & \textbf{Map}
    & & \textbf{SR} $\uparrow$ & \textbf{SPL} $\uparrow$
    & \textbf{SR} $\uparrow$ & \textbf{SPL} $\uparrow$
    & \textbf{SR} $\uparrow$ & \textbf{SPL} $\uparrow$ \\
    \midrule
    Goat\cite{chang2023goat}& CVPR'24 & \cmark & \xmark & \xmark& 74.2& 45.5 & 17.2& 33.8 & 24.4& 38.2 & 15.2 \\
    DAgRL\cite{yokoyama2024hm3dovon}& IROS'24& \cmark & \xmark & \xmark& 64.4& 41.3 & 21.2& 37.6 & 25.7& 32.1 & 18.4 \\
    ImagineNav\cite{zhao2025imaginenav}& ICLR'25& \cmark & \xmark & \xmark& 68.9& 43.2 & 18.9& 53.0 & 23.8& 47.5 & 26.9 \\
    UniGoal\cite{yin2025unigoal}& CVPR'25& \cmark & \xmark & \xmark& 71.6& 41.0 & 16.4& 54.5 & 25.1& 42.8 & 27.3 \\
    3D-Mem\cite{yang20253d}& CVPR'25& \cmark & \cmark & \xmark& \second{52.7}& 52.8 & 28.5& 49.6 & 29.4& 69.1 & \textbf{48.9} \\
    MTU3D\cite{zhu2025move}& ICCV'25& \cmark & \cmark & \xmark& 63.9& 55.0 & 23.6& 45.0 & 14.7& 52.2 & 30.5 \\
    TANGO\cite{ziliotto2025tango}& CVPR'25& \cmark & \cmark & \xmark& 57.4& 37.1 & 19.9& 35.5 & 19.5& 32.1 & 16.5 \\
    NaviFormer\cite{xie2025naviformer}& AAAI'25& \cmark & \cmark & \xmark& 68.1& 61.3 & 29.6& 40.1 & 15.1& 44.9 & 32.5 \\
    MSGNav\cite{huang2025msgnav}& CVPR'26& \cmark & \cmark & \xmark& 57.3& \second{74.1} & 33.4& 48.3 & 27.0& 52.8 & 30.8 \\
    SSMG-Nav\cite{niu2026ssmg}& ICRA'26& \cmark & \cmark & \xmark& 62.5& 59.5 & 33.7& 42.0 & 19.1& 46.5 & 34.1 \\   
    AstraNav-Memory\cite{ren2025astranav} & CVPR'26& \cmark & \cmark & \xmark& 55.0& 65.6 & \second{35.4}& \second{62.5} & \second{34.9}& \second{69.5} & 43.0 \\
    \midrule
    \textbf{LoopNav (Ours)}
      & 
      & \cmark & \cmark & \cmark
      & \cellcolor{cyan!10}\textbf{7.8}
      & \cellcolor{cyan!10}\textbf{75.3} & \cellcolor{cyan!10}\textbf{43.7}
      & \cellcolor{cyan!10}\textbf{72.1} & \cellcolor{cyan!10}\textbf{43.8}
      & \cellcolor{cyan!10}\textbf{83.0} & \cellcolor{cyan!10}\second{45.7} \\
    \multicolumn{5}{@{}l}{
      \textbf{Gain vs. best baseline (pp)}
    }
      & \cellcolor{cyan!10}\textbf{+44.9}
      & \cellcolor{cyan!10}\textbf{+1.2}
      & \cellcolor{cyan!10}\textbf{+8.3}
      & \cellcolor{cyan!10}\textbf{+9.6}
      & \cellcolor{cyan!10}\textbf{+8.9}
      & \cellcolor{cyan!10}\textbf{+13.5}
      & \cellcolor{cyan!10} \\
    \bottomrule
  \end{tabular*}
  \par\vspace{3pt}
  \noindent
  \raggedright
  \footnotesize\textit{Note:} All results are reported in percentages (\%). Osc. Fail. denotes the fraction of failed episodes attributed to decision oscillation for reproduced methods. Higher SR/SPL and lower oscillation failure are better. Map: a global top-down map provided to the decision module as reasoning context. Best and second-best results are shown in bold and \underline{underline}, respectively.
\end{table}

\subsubsection{Failure Mode Analysis}
\begin{figure}[!htbp]
    \centering
    \IfFileExists{Figure-LoopNav/Figure4-Failure_new.png}{%
      \includegraphics[width=.63\linewidth]{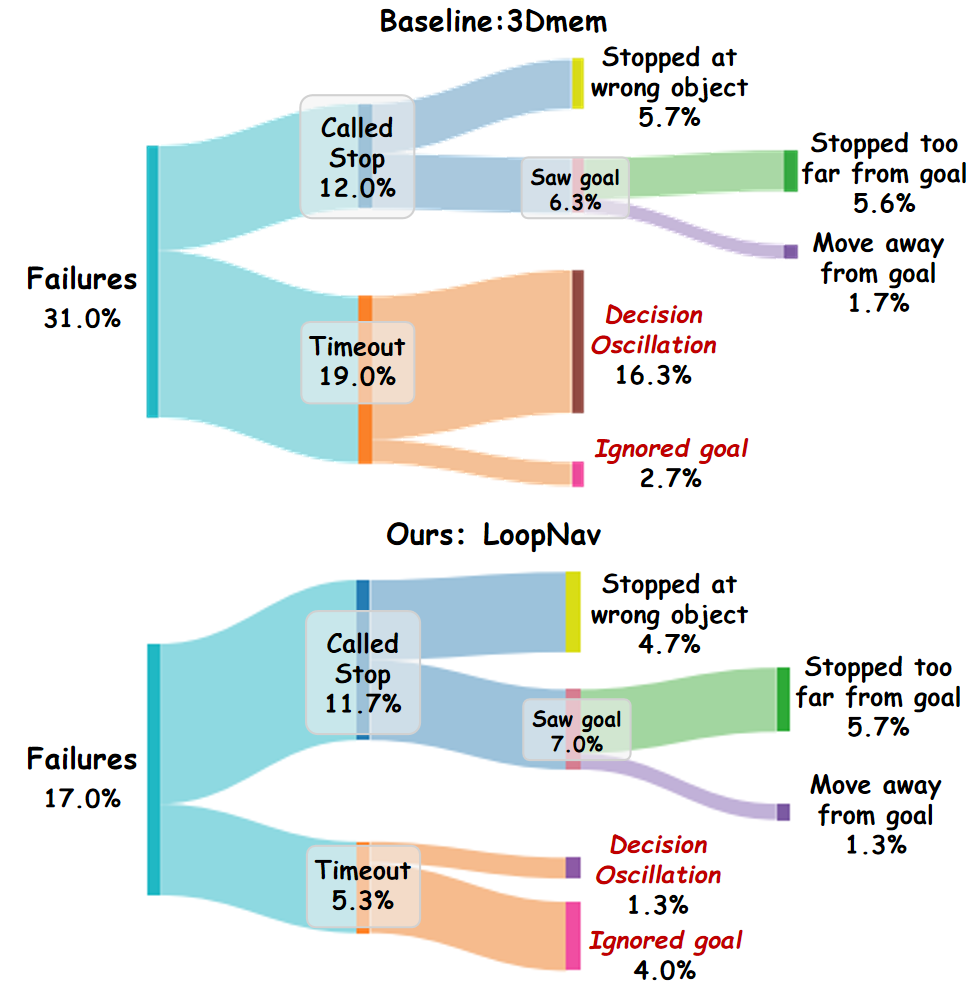}%
    }{%
      \includegraphics[width=\linewidth]{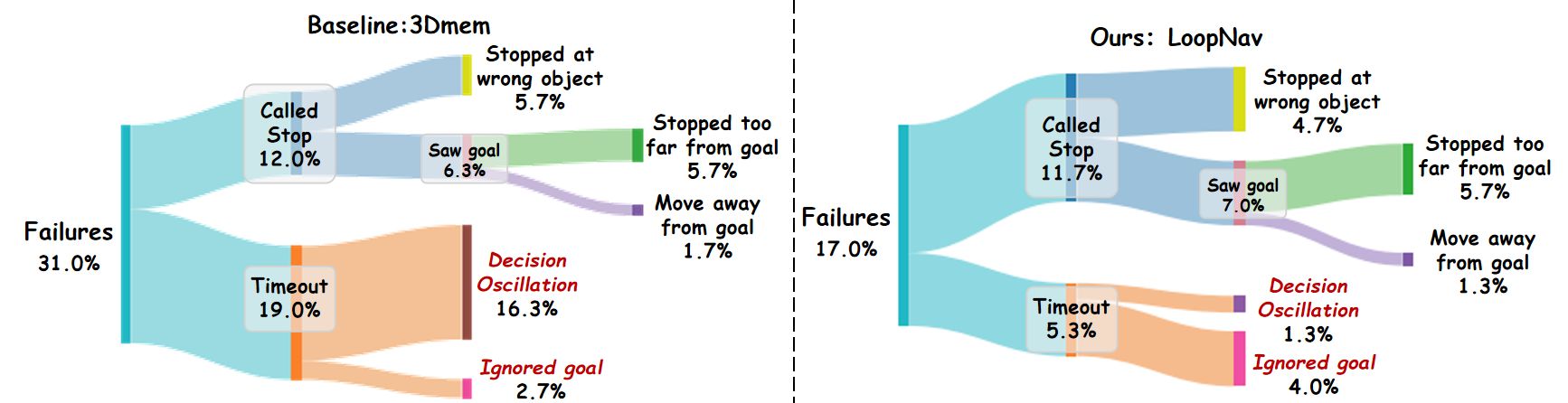}%
    }
    \caption{Failure-mode decomposition of 3D-Mem and LoopNav across 300 simulation episodes.}
    \label{fig:Failure_tasks_analysis}
\end{figure}

Oscillation accounts for $7.8\%$ of LoopNav failures, compared with $52.7\%$--$74.2\%$ for the baselines. To assess how much this difference contributes to overall performance (Q3), we compare LoopNav with 3D-Mem, the baseline with the lowest share of oscillation-related failures. Across 300 episodes (Fig.~\ref{fig:Failure_tasks_analysis}), the overall failure rate falls from $31.0\%$ to $17.0\%$, while oscillation-induced timeouts fall from $16.3\%$ to $1.3\%$ of all episodes. The 15-point reduction in these timeouts accounts for the net 14-point reduction in failures. We next examine how the agent represents accumulated evidence and uses it to select targets.

\subsubsection{Spatial Reasoning Analysis}
To test whether accumulated observations remain usable as a task sequence progresses (Q2), we compare spatial question answering with fragmented memory and the synthesized top-down map. We randomly sample episodes, draw 10--15 questions per scene from a predefined set, and query the agent after each of seven subtasks.

\begin{table}[!htbp]
  \centering
  \caption{\textbf{Spatial question-answering accuracy (\%)} after each subtask using fragmented memory and the synthesized top-down spatial map.}
  \label{tab:spatial-cognition}
  \footnotesize
  \setlength{\tabcolsep}{1.0pt}
  \renewcommand{\arraystretch}{1.10}

  \begin{tabular*}{\columnwidth}{
    @{\extracolsep{\fill}}
    l c c c c c c c c
    @{}
  }
    \toprule
    \multirow{2}{*}[-2pt]{\textbf{Memory}} &
    \multicolumn{7}{c}{\textbf{Subtask}} &
    \multirow{2}{*}[-2pt]{\textbf{Avg.}} \\
    \cmidrule(lr){2-8}
    & \textbf{\(T_1\)} & \textbf{\(T_2\)} & \textbf{\(T_3\)}
    & \textbf{\(T_4\)} & \textbf{\(T_5\)} & \textbf{\(T_6\)}
    & \textbf{\(T_7\)} & \\
    \midrule
    Fragmented Memory
      & 62.3 & 68.7 & 74.1 & 72.5 & 70.2 & 69.8 & 65.6 & 69.0 \\
    Top-Down Map
      & \textbf{78.5}& \textbf{84.2}& \textbf{88.9}& \textbf{95.3}& \textbf{96.7}& \textbf{94.1}& \textbf{92.7}& \textbf{90.1} \\
    \bottomrule
  \end{tabular*}
\end{table}

The top-down map yields higher accuracy at every subtask, averaging $90.1\%$ versus $69.0\%$ for fragmented memory (Table~\ref{tab:spatial-cognition}). The gap widens from 16.2 percentage points at $T_1$ to 27.1 at $T_7$. Fragmented memory peaks at $74.1\%$ at $T_3$ and declines to $65.6\%$ by $T_7$, whereas map-based accuracy remains above $92\%$ from $T_4$ onward. This pattern suggests that placing objects, viewpoints, and frontiers in a common frame helps preserve access to spatial relations as observations accumulate.

\subsection{Ablation Study}
\subsubsection{Memory and map components}
To test whether these spatial representations also support navigation (Q2), we remove one component at a time over 282 HM3D episodes (Table~\ref{tab:ablation_detailed}). Removing the semantic map lowers SR and increases DtG, consistent with less precise target localization. Removing the semantic-free geometric map yields the largest SR drop ($83.0\%$ to $59.2\%$), even as SPL rises from $45.7\%$ to $48.3\%$. The geometric map thus contributes most clearly to goal completion.

Removing consistency gating produces the largest increase in DtG ($0.64$ to $0.94\,\mathrm{m}$), consistent with its role in filtering unreliable observations. Removing Action Memory reduces SR by 22.8 percentage points while DtG increases by just $0.09\,\mathrm{m}$. This gap raises a question that endpoint metrics alone cannot resolve. Does access to recent decisions suffice to prevent oscillation, or must the agent also use them to constrain candidate selection?

\begin{table}[!htbp]
  \centering
  \caption{
    \textbf{Component ablation} on HM3D over 282 evaluation episodes.
    SR and SPL are reported in percentages, and DtG in meters.
  }
  \label{tab:ablation_detailed}
  \small
  \setlength{\tabcolsep}{3.5pt}
  \renewcommand{\arraystretch}{1.20}
  \begin{tabularx}{0.85\columnwidth}{@{}L rrr@{}}
    \toprule
    \textbf{Method}
      & \textbf{SR}$\uparrow$& \textbf{SPL}$\uparrow$& \textbf{DtG}$\downarrow$ \\
    \midrule
    \textbf{LoopNav (Full)}& \textbf{83.0}& \second{45.7}& \textbf{0.64} \\
    w/o Action Memory& 60.2& 29.1& 0.73 \\
    w/o Semantic Top-Down Map& 69.9& 36.8& 0.85 \\
    w/o Semantic-Free Top-Down Map& 59.2& \textbf{48.3}& \second{0.69} \\
    w/o Consistency Comparison& \second{76.6}& 42.1& 0.94 \\
    \bottomrule
  \end{tabularx}
\end{table}

\subsubsection{History input and oscillation control}
To separate these effects (Q2--Q3), we vary whether the VLM receives recent decisions and whether Eq.~\ref{eq:osc-decision} explicitly reranks candidates. We hold perception, the VLM, and the planner fixed and compare SR, DOR, and RVR within an independent rerun (Table~\ref{tab:mechanism-control}).

Providing history alone raises SR from $46.04\%$ to $60.07\%$, yet both DOR and RVR increase. Oscillation control alone reduces both rates. Adding control to history input raises SR by a further 21.22 percentage points and lowers DOR from $59.88\%$ to $11.09\%$ and RVR from $50.13\%$ to $28.12\%$. The combined system also outperforms a fixed switching penalty on all three metrics. These results suggest that history helps the agent reach more goals, while explicitly penalizing recurrent target choices helps limit both decision reversals and spatial revisits.

\begin{table}[!htbp]
  \centering
  \caption{\textbf{Controlled mechanism comparisons (\%).} An independent rerun on the main-table episodes; its full-system SR is reported separately from Table~\ref{tab:main-results}.}
  \label{tab:mechanism-control}
  \footnotesize
  \setlength{\tabcolsep}{3.5pt}
  \renewcommand{\arraystretch}{1.05}
  \begin{tabular*}{0.74\columnwidth}{@{\extracolsep{\fill}} l rrr @{}}
    \toprule
    \textbf{Variant} & \textbf{SR}$\uparrow$ & \textbf{DOR}$\downarrow$ & \textbf{RVR}$\downarrow$ \\
    \midrule
    Neither & 46.04 & 53.77 & 47.62 \\
    History input only & 60.07 & 59.88 & 50.13 \\
    Osc. Control only & 62.95 & 42.08 & 38.11 \\
    Fixed switch penalty & 60.43 & 37.49 & 39.63 \\
    LoopNav (both) & \textbf{81.29} & \textbf{11.09} & \textbf{28.12} \\
    \bottomrule
  \end{tabular*}
\end{table}

\subsubsection{Hyperparameter Analysis}
Having isolated the roles of memory and oscillation control, we examine how their thresholds and history length affect performance. The main evaluation uses $\tau=0.60$ and $\epsilon=5$. The GOAT-Bench sweeps in Table~\ref{tab:hyperparameter-sensitivity}(a--b) use separate episode sets, so we compare settings within each sweep.

Raising the memory update threshold $\tau$ from 0.30 to 0.60 increases precision from $75.10\%$ to $90.39\%$ while reducing recall from $93.60\%$ to $75.42\%$. SR rises by 8.41 points. At 0.70, recall falls another 6.43 points without a precision gain, and SR drops to $73.37\%$. Thus, stricter filtering helps only while the gain in precision offsets the loss of evidence.

To assess when to intervene, we vary $\epsilon$. A lower threshold activates the history penalty more readily. Both earlier intervention and a more permissive threshold yield more oscillation-related failures and lower SR than $\epsilon=5$, which gives the lowest Osc.\ Fail.\ ($9.15\%$) and highest SR ($80.78\%$) in this sweep.

To assess how much history to retain, we vary $K$ on 50 randomly sampled HM3D episodes (Table~\ref{tab:hyperparameter-sensitivity}(c)). SR rises from $62.14\%$ without history to $82.67\%$ at $K=8$, then falls to $79.72\%$ at $K=10$. Extending the window beyond eight decisions therefore provides no further gain in this comparison.

\begin{table}[!htbp]
  \centering
  \caption{\textbf{Hyperparameter sensitivity.} (a-b) GOAT-Bench threshold sweeps for $\tau$ and $\epsilon$; (c) history length $K$ on 50 randomly sampled HM3D episodes.}
  \label{tab:hyperparameter-sensitivity}
  \footnotesize
  \renewcommand{\arraystretch}{1.10}

  % Left subtable
  \begin{minipage}[t]{0.58\columnwidth}
    \centering
    \textbf{(a) Consistency Gating}

    \setlength{\tabcolsep}{1.2pt}
    \begin{tabular*}{\linewidth}{
      @{\extracolsep{\fill}} c c c c @{}
    }
      \toprule
      \multirow{2}{*}{$\boldsymbol{\tau}$} &
      \textbf{Update} &
      \textbf{Update} &
      \multirow{2}{*}{\textbf{SR} $\uparrow$} \\
      & \textbf{Prec.} $\uparrow$
      & \textbf{Recall} $\uparrow$
      & \\
      \midrule
      0.30 & 75.10 & \textbf{93.60} & 71.36 \\
      0.40 & 80.13 & 83.20 & 74.49 \\
      0.50 & 82.37 & 79.79 & 78.02 \\
      0.60 & \textbf{90.39} & 75.42 & \textbf{79.77} \\
      0.70 & 89.35 & 68.99 & 73.37 \\
      \bottomrule
    \end{tabular*}
  \end{minipage}
  \hfill
  % Right subtable
  \begin{minipage}[t]{0.38\columnwidth}
    \centering
    \textbf{(b) Oscillation Control}

    \setlength{\tabcolsep}{1.2pt}
    \begin{tabular*}{\linewidth}{
      @{\extracolsep{\fill}} c c c @{}
    }
      \toprule
      \multirow{2}{*}{$\boldsymbol{\epsilon}$} &
      \textbf{Osc.} &
      \multirow{2}{*}{\textbf{SR} $\uparrow$} \\
      & \textbf{Fail.} $\downarrow$
      & \\
      \midrule
      2 & 14.04 & 74.23 \\
      3 & 12.10 & 76.13 \\
      4 & 10.92 & 78.14 \\
      5 & \textbf{9.15} & \textbf{80.78} \\
      6 & 12.30 & 75.50 \\
      \bottomrule
    \end{tabular*}
  \end{minipage}

  % (c) History-window sensitivity: separate 50-episode HM3D study.
  \par\vspace{4pt}
  \textbf{(c) History Window}
  \par\vspace{2pt}
  \setlength{\tabcolsep}{2pt}
  \begin{tabular*}{\columnwidth}{@{\extracolsep{\fill}}l*{6}{c}@{}}
    \toprule
    $K$ & 0 & 2 & 4 & 6 & \textbf{8} & 10 \\
    \midrule
    SR $\uparrow$ & 62.14 & 66.74 & 70.29 & 76.57 & \textbf{82.67} & 79.72 \\
    \bottomrule
  \end{tabular*}
\end{table}

\subsection{Real-World Evaluation}
The robot is a UnitreeGo2 with a Realsense-D435i, and VLM queries run on a remote server. Memory is reset before each trial. 

\subsubsection{Performance by goal modality}
\begin{figure}[!htbp]
    \centering
    \includegraphics[width=\linewidth]{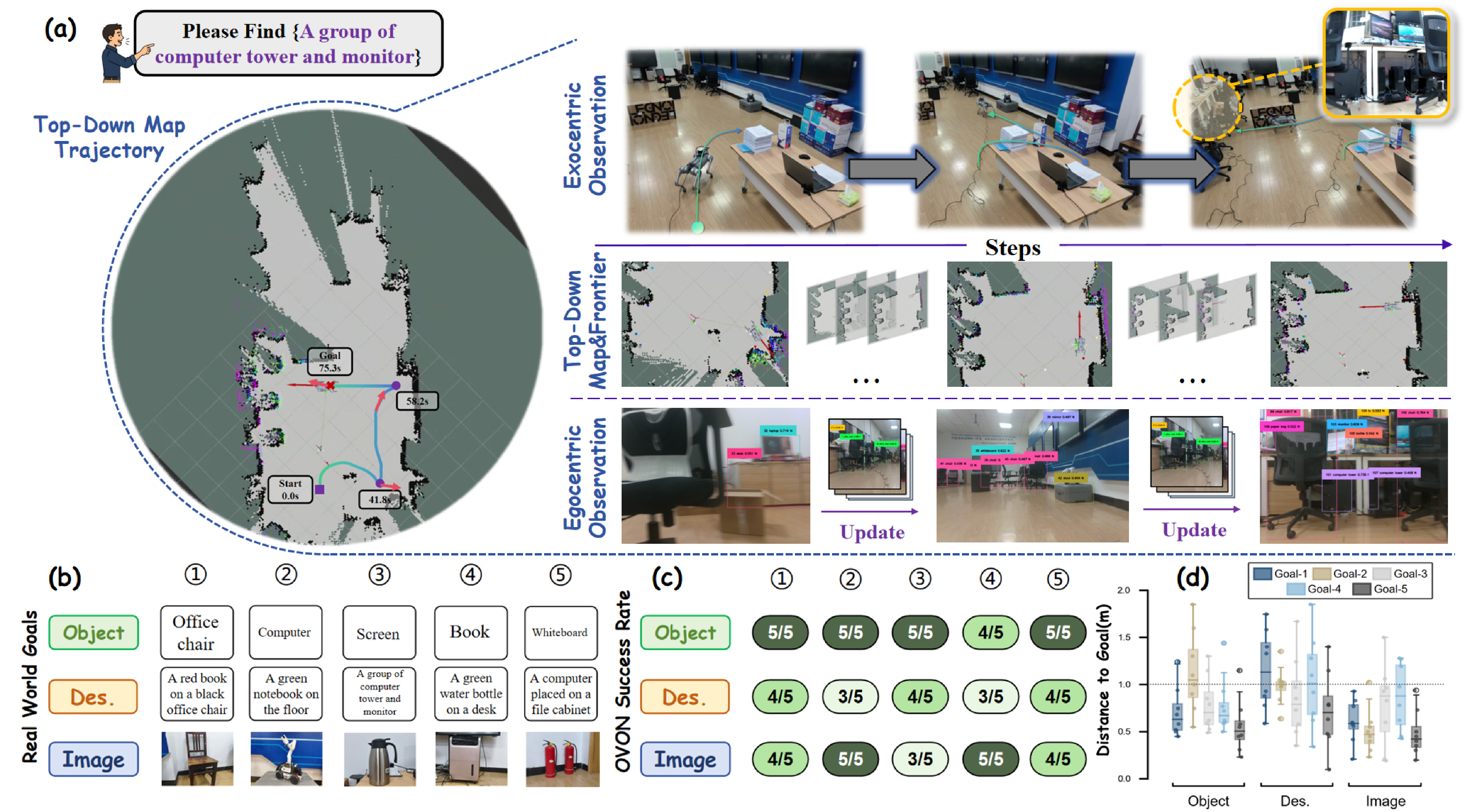}
    \caption{\textbf{Real-world Lifelong ObjectNav performance. }(a) A representative navigation episode, showing a time-stamped top-down map and trajectory (left), an exocentric observation (top right), the evolving top-down map and frontier states (middle right), and an egocentric observation (bottom right). (b) Real-world task goals comprising 15 distinct targets specified as object categories, textual instance descriptions, or reference images. For each target, we report (c) the number of successful trials out of five and (d) the final distance to the goal.}
    \label{fig:real-world-setting}
\end{figure}

We deploy LoopNav on the robot in an indoor environment. The robot executes waypoints at $0.2\,\mathrm{m/s}$ while computing its next decision. We evaluate five targets per modality and five trials per target, for 75 trials in total (Fig.~\ref{fig:real-world-setting}).

LoopNav succeeds in 63 of 75 trials ($84\%$). Success is highest for category goals (24/25, $96\%$), followed by reference images (21/25, $84\%$) and textual descriptions (18/25, $72\%$). Description goals account for seven of the twelve failures and show greater variation in final DtG, possibly because category labels and map positions omit distinguishing attributes or relations in a description. Occlusion and viewpoint changes also obscure these cues in stored images.

\subsubsection{Continuous navigation}
In a separate qualitative evaluation, the robot executes five randomly sampled multimodal subtasks in succession without resetting memory. Across 20 runs, the robot completes 76 of 100 subtasks. Successful rollouts show that it reuses previously observed objects and viewpoints across goal changes, although errors in stored positions can persist. This helps reduce unsuccessful exploration caused by oscillatory behavior in lifelong navigation.

\section{Conclusion}
We presented \textbf{LoopNav}, a closed-loop global spatial memory framework for lifelong ObjectNav that mitigates decision oscillation by coupling spatial knowledge with action feedback. It uses Consistency-Gated Memory to filter unreliable observations, a Global Spatial Map to organize objects, snapshots, and frontiers, and Closed-Loop Decision to stabilize VLM-based goal selection. Experiments on OGN, OVON, and GOAT-Bench show strong SR performance, spatial-cognition analysis validates the top-down map, and real-robot trials demonstrate indoor transfer. Future work will reduce VLM inference cost and address trajectory efficiency, long-term spatial drift, and larger real-world environments.

\bibliographystyle{IEEEtran}
\bibliography{references}

@inproceedings{savva2019habitat,
  title={Habitat: A platform for embodied ai research},
  author={Savva, Manolis and others},
  booktitle={Proceedings of the IEEE/CVF International Conference on Computer Vision},
  pages={9339--9347},
  year={2019}
}

@inproceedings{chaplot2020object,
  title={Object Goal Navigation using Goal-Oriented Semantic Exploration},
  author={Devendra Singh Chaplot and Dhiraj Gandhi and Abhinav Gupta and Ruslan Salakhutdinov},
  booktitle={Advances in Neural Information Processing Systems},
  volume={33},
  year={2020}
}

@inproceedings{yokoyama2024vlfm,
  title={Vlfm: Vision-language frontier maps for zero-shot semantic navigation},
  author={Yokoyama, Naoki and Ha, Sehoon and Batra, Dhruv and Wang, Jiuguang and Bucher, Bernadette},
  booktitle={2024 IEEE International Conference on Robotics and Automation (ICRA)},
  pages={42--48},
  year={2024},
  organization={IEEE}
}

@inproceedings{wang2023gridmm,
  title={Gridmm: Grid memory map for vision-and-language navigation},
  author={Wang, Zihan and Li, Xiangyang and Yang, Jiahao and Liu, Yeqi and Jiang, Shuqiang},
  booktitle={Proceedings of the IEEE/CVF International Conference on Computer Vision},
  pages={15625--15636},
  year={2023}
}

@inproceedings{gu2024conceptgraphs,
  title={Conceptgraphs: Open-vocabulary 3d scene graphs for perception and planning},
  author={Gu, Qiao and others},
  booktitle={2024 IEEE International Conference on Robotics and Automation (ICRA)},
  pages={5021--5028},
  year={2024},
  organization={IEEE}
}

@inproceedings{ramrakhya2023pirlnav,
  title={Pirlnav: Pretraining with imitation and rl finetuning for objectnav},
  author={Ramrakhya, Ram and Batra, Dhruv and Wijmans, Erik and Das, Abhishek},
  booktitle={Proceedings of the IEEE/CVF Conference on Computer Vision and Pattern Recognition},
  pages={17896--17906},
  year={2023}
}

@inproceedings{yang20253d,
  title={3D-mem: 3D scene memory for embodied exploration and reasoning},
  author={Yang, Yuncong and others},
  booktitle={Proceedings of the Computer Vision and Pattern Recognition Conference},
  pages={17294--17303},
  year={2025}
}

@inproceedings{ramrakhya2022habitat,
  title={Habitat-web: Learning embodied object-search strategies from human demonstrations at scale},
  author={Ramrakhya, Ram and Undersander, Eric and Batra, Dhruv and Das, Abhishek},
  booktitle={Proceedings of the IEEE/CVF Conference on Computer Vision and Pattern Recognition},
  pages={5173--5183},
  year={2022}
}

@inproceedings{khanna2024goat,
  title={Goat-bench: A benchmark for multi-modal lifelong navigation},
  author={Khanna, Mukul and others},
  booktitle={Proceedings of the IEEE/CVF Conference on Computer Vision and Pattern Recognition},
  pages={16373--16383},
  year={2024}
}

@article{yin2024sgnav,
  title={Sg-nav: Online 3d scene graph prompting for llm-based zero-shot object navigation},
  author={Yin, Hang and Xu, Xiuwei and Wu, Zhenyu and Zhou, Jie and Lu, Jiwen},
  journal={Advances in neural information processing systems},
  volume={37},
  pages={5285--5307},
  year={2024}
}

@inproceedings{yuan2024gamap,
  title={{GAMap}: Zero-Shot Object Goal Navigation with Multi-Scale Geometric-Affordance Guidance},
  author={Yuan, Shuaihang and Huang, Hao and Hao, Yu and Wen, Congcong and Tzes, Anthony and Fang, Yi},
  booktitle={Advances in Neural Information Processing Systems},
  volume={37},
  pages={39386--39408},
  doi={10.52202/079017-1244},
  year={2024}
}

@inproceedings{yin2025unigoal,
  title={UniGoal: Towards Universal Zero-shot Goal-oriented Navigation},
  author={Yin, Hang and others},
  booktitle={Proceedings of the IEEE/CVF Conference on Computer Vision and Pattern Recognition},
  year={2025}
}

@inproceedings{ziliotto2025tango,
  title={TANGO: Training-free Embodied AI Agents for Open-world Tasks},
  author={Ziliotto, Filippo and others},
  booktitle={Proceedings of the IEEE/CVF Conference on Computer Vision and Pattern Recognition},
  year={2025}
}

@inproceedings{zhu2025move,
  title={Move to Understand a 3D Scene: Bridging Visual Grounding and Exploration for Efficient and Versatile Embodied Navigation},
  author={Zhu, Ziyu and others},
  booktitle={Proceedings of the IEEE/CVF International Conference on Computer Vision},
  year={2025}
}

@article{vutetakis2025active,
  title={Active perception network for non-myopic online exploration and visual surface coverage},
  author={Vutetakis, David and Xiao, Jing},
  journal={The International Journal of Robotics Research},
  volume={44},
  number={2},
  pages={247--272},
  year={2025},
  publisher={Sage Publications Sage UK: London, England}
}

@article{li2023integrated,
  title={An integrated of decision making and motion planning framework for enhanced oscillation-free capability},
  author={Li, Zhuoren and Hu, Jia and Leng, Bo and Xiong, Lu and Fu, Zhiqiang},
  journal={IEEE Transactions on Intelligent Transportation Systems},
  volume={25},
  number={6},
  pages={5718--5732},
  year={2023},
  publisher={IEEE}
}

@inproceedings{kobayashi2022l2c2,
  title={L2c2: Locally lipschitz continuous constraint towards stable and smooth reinforcement learning},
  author={Kobayashi, Taisuke},
  booktitle={2022 IEEE/RSJ International Conference on Intelligent Robots and Systems (IROS)},
  pages={4032--4039},
  year={2022},
  organization={IEEE}
}

@article{chen2021history,
  title={History aware multimodal transformer for vision-and-language navigation},
  author={Chen, Shizhe and Guhur, Pierre-Louis and Schmid, Cordelia and Laptev, Ivan},
  journal={Advances in Neural Information Processing Systems},
  volume={34},
  pages={5834--5847},
  year={2021}
}

@inproceedings{an2022bevbert,
  title={{BEVBert}: Multimodal Map Pre-training for Language-guided Navigation},
  author={Dong An and others},
  booktitle={Proceedings of the IEEE/CVF International Conference on Computer Vision},
  pages={2737--2748},
  year={2023}
}

@inproceedings{li2024memonav,
  title={Memonav: Working memory model for visual navigation},
  author={Li, Hongxin and Wang, Zeyu and Yang, Xu and Yang, Yuran and Mei, Shuqi and Zhang, Zhaoxiang},
  booktitle={Proceedings of the IEEE/CVF Conference on Computer Vision and Pattern Recognition},
  pages={17913--17922},
  year={2024}
}

@inproceedings{chen2024mapgpt,
  title={Mapgpt: Map-guided prompting with adaptive path planning for vision-and-language navigation},
  author={Chen, Jiaqi and Lin, Bingqian and Xu, Ran and Chai, Zhenhua and Liang, Xiaodan and Wong, Kwan-Yee},
  booktitle={Proceedings of the 62nd Annual Meeting of the Association for Computational Linguistics (Volume 1: Long Papers)},
  pages={9796--9810},
  year={2024}
}

@inproceedings{zhao2024over,
  title={Over-nav: Elevating iterative vision-and-language navigation with open-vocabulary detection and structured representation},
  author={Zhao, Ganlong and Li, Guanbin and Chen, Weikai and Yu, Yizhou},
  booktitle={Proceedings of the IEEE/CVF Conference on Computer Vision and Pattern Recognition},
  pages={16296--16306},
  year={2024}
}

@inproceedings{chang2023goat,
  title={{GOAT}: {GO} to Any Thing},
  author={Matthew Chang and others},
  booktitle={Proceedings of Robotics: Science and Systems},
  doi={10.15607/RSS.2024.XX.073},
  year={2024}
}

@inproceedings{ren2025astranav,
  title={{AstraNav-Memory}: Contexts Compression for Long Memory},
  author={Junjun Hu and others},
  booktitle={Proceedings of the IEEE/CVF Conference on Computer Vision and Pattern Recognition},
  pages={8097--8109},
  year={2026}
}

@inproceedings{xie2025naviformer,
  title={Naviformer: A spatio-temporal context-aware transformer for object navigation},
  author={Xie, Wei and Jiang, Haobo and Zhu, Yun and Qian, Jianjun and Xie, Jin},
  booktitle={Proceedings of the AAAI Conference on Artificial Intelligence},
  volume={39},
  number={14},
  pages={14708--14716},
  year={2025}
}

@inproceedings{huang2025msgnav,
  title={{MSGNav}: Unleashing the Power of Multi-modal {3D} Scene Graph for Zero-Shot Embodied Navigation},
  author={Xun Huang and others},
  booktitle={Proceedings of the IEEE/CVF Conference on Computer Vision and Pattern Recognition},
  pages={37154--37163},
  year={2026}
}

@inproceedings{niu2026ssmg,
  title={{SSMG-Nav}: Enhancing Lifelong Object Navigation with Semantic Skeleton Memory Graph},
  author={Haochen Niu and Lantao Zhang and Xingwu Ji and Rendong Ying and Peilin Liu and Fei Wen},
  booktitle={2026 IEEE International Conference on Robotics and Automation (ICRA)},
  year={2026}
}

@inproceedings{ramakrishnan2021habitat,
  title={{Habitat-Matterport 3D} Dataset ({HM3D}): 1000 Large-scale {3D} Environments for Embodied {AI}},
  author={Santhosh Kumar Ramakrishnan and others},
  booktitle={Proceedings of the Neural Information Processing Systems Track on Datasets and Benchmarks},
  volume={1},
  year={2021}
}

@inproceedings{chang2017matterport3d,
  title={{Matterport3D}: Learning from {RGB-D} Data in Indoor Environments},
  author={Angel Chang and others},
  booktitle={2017 International Conference on 3D Vision (3DV)},
  pages={667--676},
  doi={10.1109/3DV.2017.00081},
  year={2017}
}

@inproceedings{wang2026explore,
  title={Explore with Long-term Memory: A Benchmark and Multimodal {LLM}-based Reinforcement Learning Framework for Embodied Exploration},
  author={Sen Wang and others},
  booktitle={Proceedings of the IEEE/CVF Conference on Computer Vision and Pattern Recognition},
  pages={37098--37108},
  year={2026}
}

@inproceedings{yokoyama2024hm3dovon,
  author    = {Yokoyama, Naoki and Ramrakhya, Ram and Das, Abhishek and Batra, Dhruv and Ha, Sehoon},
  title     = {{HM3D-OVON}: A Dataset and Benchmark for Open-Vocabulary Object Goal Navigation},
  booktitle = {2024 IEEE/RSJ International Conference on Intelligent Robots and Systems (IROS)},
  pages     = {5543--5550},
  year      = {2024},
  doi       = {10.1109/IROS58592.2024.10802709}
}

@inproceedings{zhao2025imaginenav,
  author    = {Zhao, Xinxin and Cai, Wenzhe and Tang, Likun and Wang, Teng},
  title     = {{ImagineNav}: Prompting Vision-Language Models as Embodied Navigator through Scene Imagination},
  booktitle = {The Thirteenth International Conference on Learning Representations},
  year      = {2025}
}

\end{document}